\documentclass[preprint,12pt,authoryear]{elsarticle}

\usepackage[utf8]{inputenc}
\usepackage[T1]{fontenc}
\usepackage{amssymb}
\usepackage{amsmath}
\usepackage{graphicx}
\usepackage{booktabs}
\usepackage{tabularx}
\usepackage{array}
\usepackage{threeparttable}
\usepackage{makecell}
\usepackage{rotating}
\usepackage{xurl}
\usepackage{float}
\usepackage[hidelinks]{hyperref}

\providecommand{\doi}[1]{%
  \href{https://doi.org/#1}{%
    \nolinkurl{https://doi.org/#1}%
  }%
}
\newcolumntype{L}{>{\raggedright\arraybackslash}X}
\newcolumntype{Y}{>{\centering\arraybackslash}X}
\newcommand{\PPtablefont}{\small}
\newcommand{\PPtablesetup}{%
  \setlength{\tabcolsep}{4pt}%
  \renewcommand{\arraystretch}{1.15}%
}

\graphicspath{{./}}

\newcommand{\WCincludegraphics}[2][]{%
    \includegraphics[#1]{#2}%
}

\begin{document}
\begin{frontmatter}

\title{WheatCruiser: A Mobile Proximal Phenotyping Platform for Temporal Monitoring of Wheat Stripe Rust in Breeding Trials}

% Authors and order retained from the provided manuscript.
\author[aff1,aff2,aff3]{Qingping Ling}
\author[aff2]{Jinxin Yang}
\author[aff2]{Wenzhe Deng}
\author[aff4,aff5]{Jianhui Wu}
\author[aff3]{Bo Li}
\author[aff3]{Libo Zhang}
\author[aff4]{Yunkai Yue}
\author[aff4]{Rui Yu}
\author[aff4,aff5]{Dejun Han}
\author[aff5,aff6]{Qingdong Zeng\corref{cor1}}
\ead{zengqd@nwafu.edu.cn}
\author[aff1,aff2]{Tingting Wu\corref{cor1}}
\ead{tt_wu@nwsuaf.edu.cn}
\cortext[cor1]{Corresponding authors.}

\affiliation[aff1]{organization={Hainan Institute of Northwest A\&F University},
city={Sanya}, postcode={572025}, country={China}}
\affiliation[aff2]{organization={College of Mechanical and Electronic Engineering, Northwest A\&F University},
  city={Yangling}, postcode={712100}, country={China}}
\affiliation[aff3]{organization={Yazhouwan National Laboratory},
  city={Sanya}, state={Hainan}, postcode={572024}, country={China}}
\affiliation[aff4]{organization={College of Agronomy, Northwest A\&F University},
  city={Yangling}, postcode={712100}, country={China}}
\affiliation[aff5]{organization={State Key Laboratory of Crop Stress Resistance and High-Efficiency Production, Northwest A\&F University},
  city={Yangling}, postcode={712100}, country={China}}
\affiliation[aff6]{organization={College of Plant Protection, Northwest A\&F University},
  city={Yangling}, postcode={712100}, country={China}}

\begin{abstract}
Wheat stripe rust leads to significant yield losses worldwide, and breeding wheat cultivars with improved resistance adapted to regional conditions is therefore a key objective. Meeting this objective requires efficient phenotyping of disease resistance through multi-temporal monitoring of disease development. However, current assessment still relies on manual scoring, which is labor-intensive and difficult to scale, and this limitation has motivated the development of automated proximal phenotyping platforms. In this study, we developed WheatCruiser, an autonomous field phenotyping platform integrating a high-clearance chassis, real-time kinematic (RTK) navigation, and an independent scanning mechanism for plot-level hyperspectral imaging under controlled illumination at nighttime. Across 14 assessment dates, WheatCruiser surveyed 312 plots along predefined routes, acquiring 4318 plot-level hyperspectral measurements (98.9\% of scheduled acquisitions). The normalized difference vegetation index (NDVI) showed progressively greater declines in inoculated plots with higher disease index (DI) values, while remaining relatively stable in fungicide-protected plots. DI was estimated by applying ridge regression to normalized paired spectral differences computed from 151 matched plot pairs across four assessment dates using repeated nested genotype-blocked cross-validation. The model trained on hyperspectral data across the full wavelength range from 500 to 1650~nm achieved the highest predictive performance, with an $R^2$ of 0.832 and a root mean square error (RMSE) of 11.80, compared with the model trained on five-band multispectral data acquired by an unmanned aerial vehicle (UAV) ($R^2 = 0.766$, RMSE $= 13.93$). Furthermore, minimum redundancy maximum relevance (mRMR) selected a median of 30 wavelengths from the visible and near-infrared (VNIR) range, yielding a DI estimation accuracy comparable to that obtained using all VNIR wavelengths. Models using spectra from inoculated plots alone achieved predictive performance similar to those using paired spectral differences. This study demonstrates that WheatCruiser can support multi-temporal hyperspectral monitoring of stripe rust resistance in breeding trials. Its mobility provides greater operational flexibility than fixed field infrastructure such as a gantry system, while the ground-based operation and onboard illumination support broad-range hyperspectral acquisition. In addition to stripe rust monitoring, WheatCruiser provides a versatile platform for multi-temporal field phenotyping and the assessment of multiple plant traits, facilitating more comprehensive evaluation and screening of wheat genetic resources in breeding programs.
\end{abstract}

% The original keywords are unchanged.

% Graphical abstract is omitted until an actual image is supplied.
% Add the Elsevier graphicalabstract environment here if the journal requires it.
% Highlights have NOT been invented. Supply confirmed statements separately if required.
\end{frontmatter}

\section{Introduction}

Wheat (\textit{Triticum aestivum} L.) is one of the major staple crops, yet its production is severely threatened by stripe rust, a disease caused by \textit{Puccinia striiformis} f. sp. \textit{tritici} (Pst), and wheat crops accounting for 88\% of global production are vulnerable to it \citep{Chen2005, Beddow2015}. Therefore, breeding wheat cultivars with improved resistance adapted to regional conditions is an important objective \citep{Wang2025AK58}. The disease is characterized by yellow-orange pustules arranged in stripes along leaf veins, followed by chlorosis and necrosis as infection progresses. Stripe rust epidemics differ among genotypes in the timing of symptom appearance, disease progression, and final severity \citep{Niks2015}, and these differences reflect the dynamic nature of disease phenotypes \citep{Bucksch2026Phenomics} and highlight the need of monitoring the same plots over multiple dates. Resistance evaluation in breeding trials relies largely on manual assessments of disease severity and the extent of infected canopy area, from which the disease index (DI) is derived, but such assessments are labor-intensive, subjective, and difficult to scale across large breeding populations \citep{Bock2020}.

Plant phenotyping, a technology for health checks in plants \citep{han2025plant}, enables non-destructive assessment of wheat stripe rust beyond conventional visual scoring. Previous studies have shown that RGB imagery combined with machine learning models can identify disease symptoms and quantify their severity. For example, smartphone-based tools such as OpenPheno support rapid plant phenotyping \citep{hu2025openpheno}, while StripeRust-Pocket has been developed to segment stripe rust lesions and estimate disease severity from individual wheat leaf images \citep{Liu2024StripeRustPocket}. Visible and near-infrared (VNIR) hyperspectral imaging has also been applied to investigate the early development of stripe rust in wheat leaves \citep{Yao2019}, while hyperspectral reflectance across the visible and shortwave-infrared (Vis-SWIR) region has been used to classify stripe rust severity at leaf and canopy scales \citep{Cross2024StripeRust}. Although these studies demonstrated the potential of imaging and spectroscopy for disease assessment, measurements focused on individual leaves or localized canopy areas are not sufficient for multi-temporal phenotyping across large breeding trials.

To expand field coverage and increase phenotyping throughput, various field high-throughput phenotyping platforms (HTPPs) have been developed, which can be broadly grouped into three categories according to their sensing scale and deployment mode: unmanned aerial vehicle (UAV) based aerial platforms, fixed gantry systems, and mobile ground platforms. UAV-based platforms equipped with RGB, multispectral, hyperspectral, or thermal cameras enable rapid surveys of large breeding trials and non-destructive assessment of canopy traits \citep{Shi2016, Tattaris2016}. Previous studies have used UAV-based multispectral imaging to monitor wheat stripe rust and stem rust, finding strong correlations between vegetation indices and disease progression \citep{Blasch2023WheatRust}. UAV-based hyperspectral imaging has also been applied to detect stripe rust before visible symptoms appear, with a model combining pigment information and spectral indices achieving an overall classification accuracy of 78.1\% seven days after inoculation \citep{Guo2024}. Advances in sensor miniaturization and flight automation have broadened the range of applications for UAVs, but payload capacity and flight endurance still limit the amount of imaging sensors that can be carried and the volume of data obtainable in a single flight \citep{XuLi2022GroundRobots}. As with passive optical imaging, measurements also depend on adequate ambient illumination. Changes in sunlight and cloud cover can affect spectral reflectance across flights, requiring careful radiometric calibration using reference panels, irradiance measurements, or sophisticated light calibration models \citep{Swaminathan2024UAVCalibration}. These challenges are particularly important in multi-temporal experiments, where spectral data collected on different dates must be directly comparable.

Fixed gantry systems provide automated field phenotyping through sensor units that move over designated experimental areas. The Field Scanalyzer, for example, uses a rail-mounted system with multiple sensors to monitor crop development throughout the growing season \citep{Virlet2017}. TraitDiscover also integrates multiple types of imaging sensors with positioning system, and imaging capture at nighttime has beenconducted to support data acquisition under controlled illumination \citep{xu2025nighttime,xu2025traitdiscover}. 
These systems can accommodate relatively large sensor payloads and provide stable sensor positioning for repeated measurements of the same plots. However, their reliance on fixed tracks and permanent infrastructure limits deployment to designated sites and entails substantial construction and maintenance costs.

Mobile ground platforms offer an alternative approach to field phenotyping, allowing proximal measurements with greater flexibility in field deployment. BreedVision integrated multiple imaging sensors for field phenotyping in cereal crops, but relied on a tractor for movement \citep{Busemeyer2013}. Phytobike used a push-broom hyperspectral camera with an independent scanning mechanism to detect wheat stripe rust, achieving an overall pixel classification accuracy of 92.9\% and an F1 score of 0.84 for stripe rust. However, this platform required manual movement between plots \citep{Bohnenkamp2019}. Phenocart combined RGB and modified near-infrared cameras with spectroradiometers to estimate stripe rust severity in wheat breeding trials, achieving Spearman correlations between 0.50 and 0.61 for model prediction and manually assessed disease scores. This platform also required manual movement between plots \citep{Koc2022}. Self-propelled platforms have also been developed for wheat phenotyping \citep{PerezRuiz2020,Su2025}, with autonomous navigation and trajectory tracking investigated by \citet{Hu2025}. In addition, our research group has developed a mobile phenotyping platform that integrates RTK-GNSS navigation with multispectral 3D sensing for spatio-temporal monitoring of wheat stripe rust (Wu et al., unpublished results).

This study presents WheatCruiser, a mobile proximal phenotyping platform designed to automate multi-temporal stripe rust assessment in wheat breeding trials through hyperspectral imaging. Firstly, the performance of field operation and data acquisition by WheatCruiser was evaluated, and temporal canopy dynamics associated with stripe rust development were characterized using the normalized difference vegetation index (NDVI). Secondly, normalized paired spectral differences between inoculated and fungicide-protected plots were used to develop predictive models of disease index (DI), and the predictive performance of the model trained on hyperspectral data captured by WheatCruiser was compared with that trained on UAV-based multispectral data. Finally, the effects of spectral coverage and wavelength selection on DI estimation were analyzed using two hyperspectral ranges together with two wavelength selection methods, minimum redundancy maximum relevance (mRMR) and competitive adaptive reweighted sampling (CARS).

\section{Materials and methods}

\subsection{Field Experiment design}

\begin{figure}[H]
 \centering
 \WCincludegraphics[width=\textwidth]{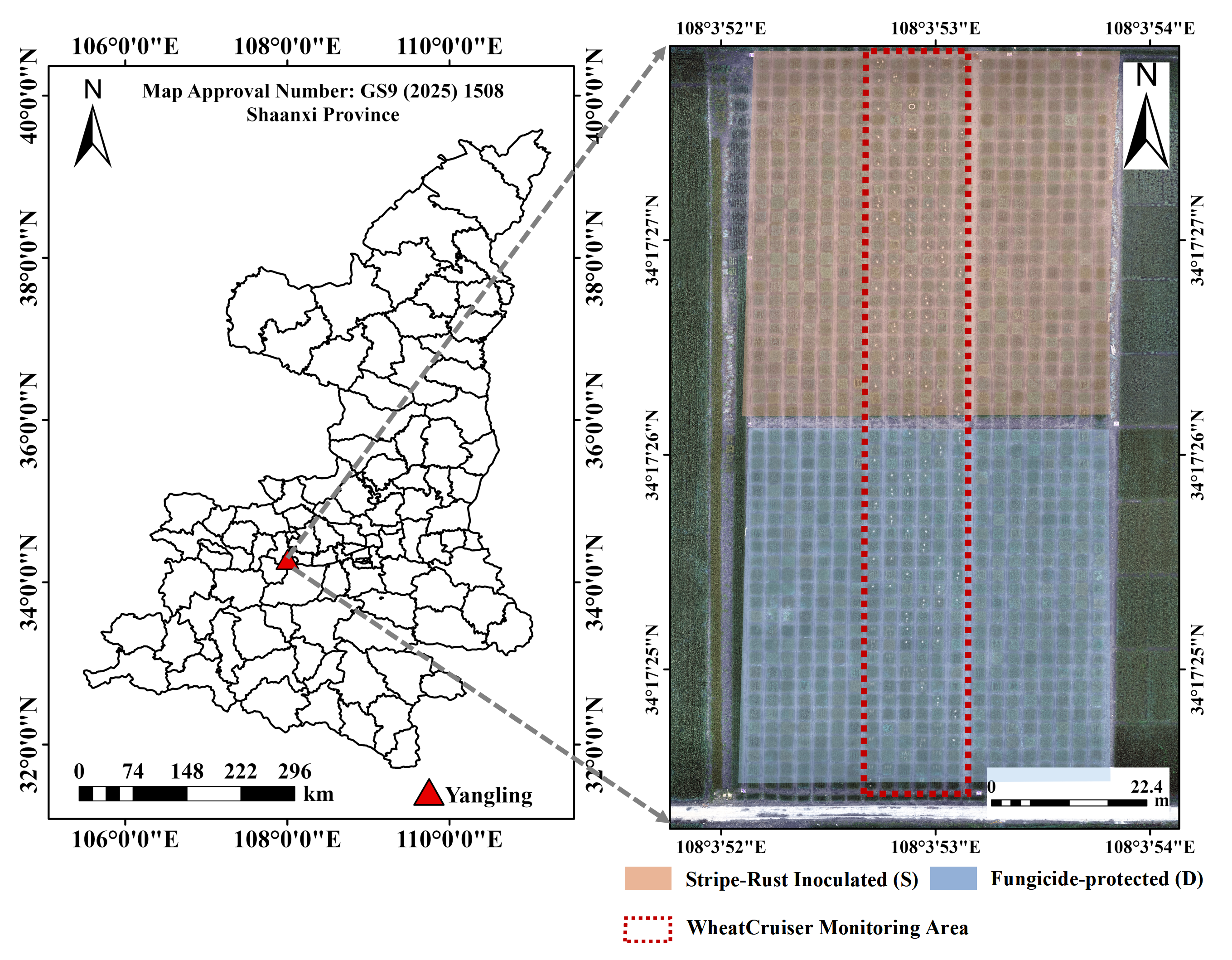}
 \caption{Study area, field experimental layout, and multi-temporal observation range of WheatCruiser. The left panel shows the experimental site in Yangling, Shaanxi Province, China, and the right panel shows the field layout. The shaded areas indicate the S and D treatments, including the six plot columns monitored by WheatCruiser across observation dates.}
 \label{fig:study_area}
\end{figure}

The field experiment was conducted at the Western Experimental Farm of Northwest A\&F University in Yangling, Shaanxi Province, China (108.062$^{\circ}$E, 34.289$^{\circ}$N; approximately 520~m above sea level; Figure~\ref{fig:study_area}), and this region is characterized by a warm-temperate, semi-humid continental monsoon climate.

Wheat was sown on November 6, 2025, and harvested on June 12, 2026. A total of 463 wheat germplasm accessions were evaluated. Of these, 458 were represented by one plot per treatment, while five standard reference cultivars (Xiaoyan 22, Zhoumai 18, Bainong 207, Jimai 22, and Xinong 511) were represented by 12, 13, 12, 12, and 13 plots per treatment, respectively, giving 1040 plots in total. The inoculated plots (S) and fungicide-protected plots (D) were paired by genotype. The two treatments were laid out in parallel and separated by isolation barriers. Each plot measured approximately 1.5 m × 1.2 m, containing six rows with an inter-row spacing of approximately 20 cm, and adjacent plots were separated approximately 60 cm apart. WheatCruiser monitored a subset of the trial comprising six designated plot columns (Figure~\ref{fig:study_area}), covering 312 plots arranged in 156 S/D pairs. Field monitoring was conducted on 14 dates between March 24 and May 20, 2026, and only the first two surveys were conducted before inoculation. Five plot pairs were excluded because wheat lodging affected the quality of the hyperspectral data, leaving 151 S/D plot pairs (302 plots) for model development. Unmanned aerial vehicle (UAV) multispectral imagery was also obtained over the same trial as a reference for conventional multispectral monitoring.

A mixed inoculum containing \textit{Puccinia striiformis} f. sp. \textit{tritici} races CYR32, CYR33, and CYR34 was used to inoculate wheat plants for S treatment on March 28, 2026, between the green-up and jointing stages. The inoculum was applied by dusting, and the plants were subsequently covered with plastic film for 8--10~h to maintain humidity. The D plots were treated with tebuconazole during the peak period of stripe rust spore dispersal to suppress stripe rust development. All other agronomic management practices were identical between the two treatments.

\subsection{Manual assessment}

Stripe rust severity was manually assessed on April 17, 23, and 28, and May 3, 8, and 14, 2026. All assessments were conducted by the same assessor. As disease symptoms were not sufficiently developed during the first two assessments, the corresponding imaging data and DI values were excluded from model development. Manual assessment recorded up to three severity levels in each plot to capture within-plot variation in disease severity, together with the corresponding infection type (IT) and the proportion of the canopy area (P), in addition to an overall disease severity (DS). DI was calculated as

\begin{equation}
DI =
\frac{\displaystyle\sum_{k=1}^{m} DS_k P_k}{100}
\label{eq:di}
\end{equation}

where $DS_k$ is the $k$th disease severity level expressed as a percentage, $P_k$ is its corresponding canopy area percentage, and $m$ is the number of recorded severity levels ($m\leq3$). The resulting DI ranged from 0 to 100. IT was recorded separately and was not included in the DI calculation. For the analysis of temporal canopy changes, the 151 matched plot pairs were classified into five groups based on DI assessed in the S plots on May 8, namely G1 ($DI=0$), G2 ($0<DI\leq20$), G3 ($20<DI\leq40$), G4 ($40<DI\leq60$), and G5 ($DI>60$).

\subsection{WheatCruiser Phenotyping Platform}

\subsubsection{Hardware and Sensor Configuration}

\begin{figure}[H]
    \centering
    \WCincludegraphics[width=\linewidth]{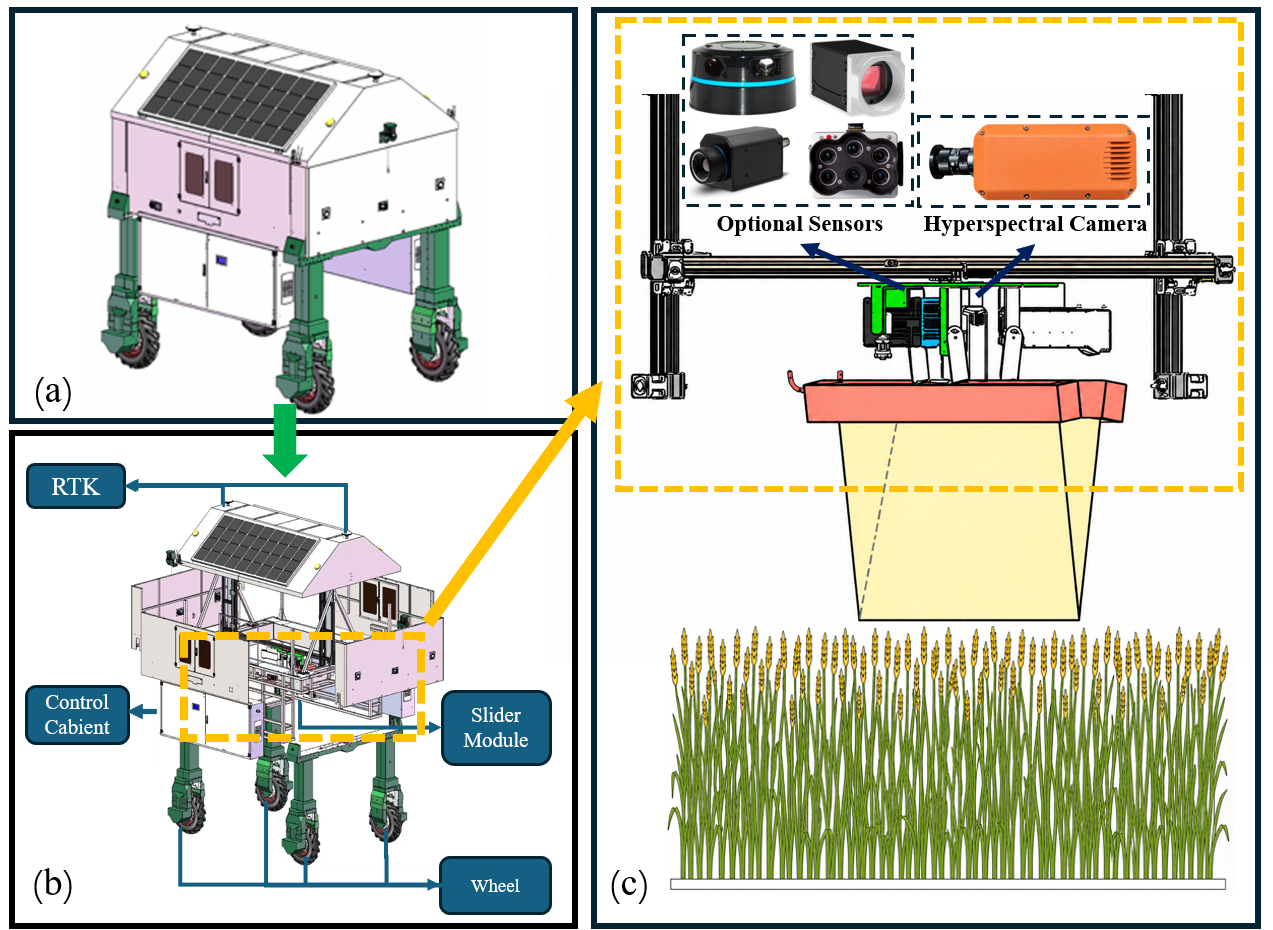}
    \caption{WheatCruiser platform and sensor configuration. (a) Overall design. (b) Main platform components, including the RTK positioning system, control cabinet, linear motion stage, and mobile chassis. (c) Linear motion stage and plot-level hyperspectral scanning under controlled artificial illumination.}
    \label{fig:wheatcruiser}
\end{figure}

The mechanical design and sensor configuration of WheatCruiser are shown in Figure~\ref{fig:wheatcruiser}. The platform measures 3.05~m $\times$ 2.40~m $\times$ 3.00~m (length $\times$ width $\times$ height), with a ground clearance of 1.50~m beneath the chassis and a rated chassis payload of 200~kg. The wheel track can be adjusted between 1.35 and 1.65~m using three mounting positions, with a track width of 1.65~m adopted in this experiment. During operation, the wheels traveled along access lanes on both sides of the wheat plots at a speed of $0.6~\mathrm{m\,s^{-1}}$, allowing the chassis to straddle the canopy. Once positioned at a plot, the linear stage translated the camera for scanning. WheatCruiser is applicable to field conditions with access lanes wider than 0.6~m and terrain slopes below 15$^\circ$.

The platform integrates a high-clearance chassis with four-wheel independent drive and steering, an RTK positioning system, an onboard industrial computer, a two-axis linear motion stage, a controlled light source, and a push-broom hyperspectral camera (FS-14, FIGSPEC, China). The platform can also be equipped with other sensors, including LiDAR, three-dimensional (3D) laser scanners, RGB cameras, chlorophyll fluorescence sensors, etc., to support broader plant phenotyping applications.

Plot navigation relied on an RTK system that provided position and heading information, with a nominal positioning accuracy of 1~cm~$+$~1~ppm, and a positioning tolerance of ±50 mm. Power was supplied by two 48 V, 200 Ah batteries, sustaining continuous operation for more than 8 hours in the field. The maximum operating power was approximately 3.8~kW, including 2.0~kW for the halogen lamps. The main technical specifications are summarized in Table~\ref{tab:wheatcruiser_specs}.

\begin{table}[H]
\centering
\caption{Main technical specifications of the WheatCruiser phenotyping platform.}
\label{tab:wheatcruiser_specs}
\PPtablefont
\PPtablesetup
\begin{tabularx}{\textwidth}{LL}
\toprule
Parameter & Specification \\
\midrule
Overall dimensions (L $\times$ W $\times$ H) & 3.05 $\times$ 2.40 $\times$ 3.00~m \\
Ground clearance & 1.50~m \\
Adjustable wheel track & 1.35--1.65~m (three positions) \\
Wheel track used in this experiment & 1.65~m \\
Maximum travel speed & 1.5~m~s$^{-1}$ \\
Turning radius & Approximately 4.5~m \\
Motion modes & Forward, backward, in-place rotation, and lateral translation \\
Unloaded vehicle mass & 980~kg \\
Rated chassis payload & 200~kg \\
Horizontal travel of linear stage & 0--1.30~m \\
Adjustable sensor height above ground & 1.50--2.50~m \\
Linear-stage speed & 0.06~m~s$^{-1}$ \\
Linear-stage payload & 20~kg \\
Maximum operating power & 3.8~kW \\
Illumination power & 2.0~kW \\
\bottomrule
\end{tabularx}
\end{table}

The linear motion stage comprised a vertical lifting axis and a horizontal scanning axis. The height of the sensor module above the ground could be adjusted from 1.50 to 2.50~m to accommodate different canopy heights, while the horizontal axis provided a maximum travel distance of 1.30~m. The linear motion assembly supported a payload of up to 20~kg and could carry multiple imaging sensors simultaneously. For this experiment, the hyperspectral camera and light source were mounted on the same moving assembly, so that their relative imaging geometry was fixed throughout each scan.

Scanning each plot took approximately 20~s, and travel between adjacent plots took approximately 10~s, corresponding to a theoretical throughput of 120 plots per hour. The estimated time required to scan 312 plots was 2.6~h, excluding turning, platform deployment, and preparation.

\subsubsection{Control System and Acquisition Workflow}

\begin{figure}[H]
    \centering
    \WCincludegraphics[width=\textwidth]{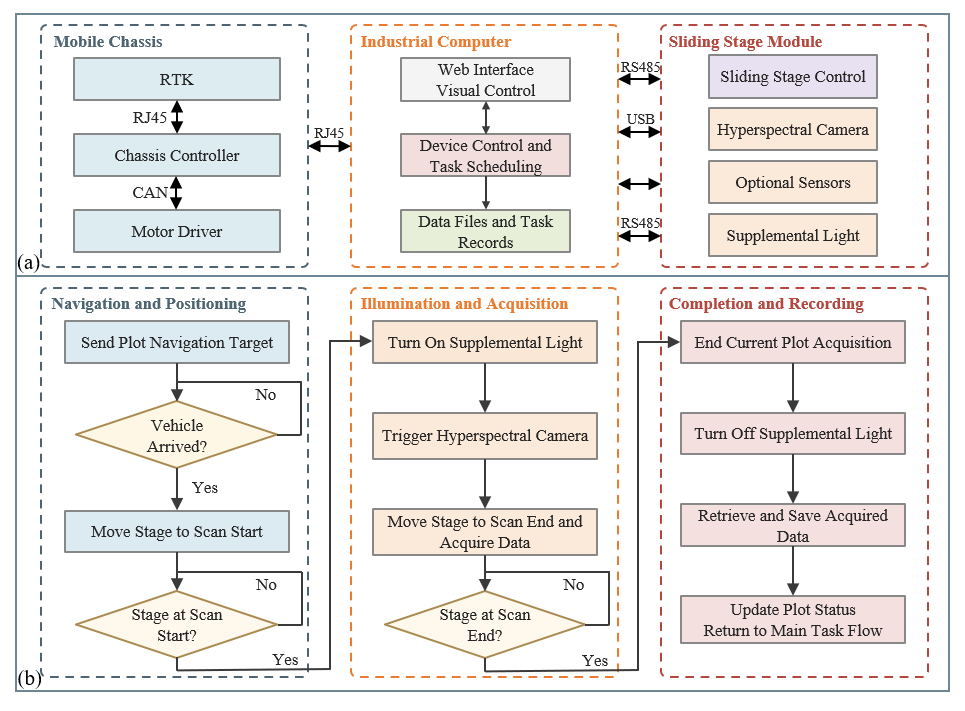}
    \caption{Control system and plot-level acquisition workflow of WheatCruiser. (a) Control system architecture. (b) Automated hyperspectral acquisition workflow.}
    \label{fig:control_workflow}
\end{figure}

An onboard industrial computer handled device control, task scheduling, and data recording through an integrated web-based interface that supported field map management and sensor configuration. The control system and the plot-level acquisition workflow are illustrated in Figure~\ref{fig:control_workflow}. WheatCruiser followed predefined field routes using RTK position and heading information rather than perception-based autonomous path planning. Upon arrival at each plot, the control system coordinated stage motion, illumination, and image acquisition through commands and status feedback. Navigation and data acquisition were performed automatically under operator supervision.

\subsection{Image acquisition and data extraction}

\subsubsection{Proximal hyperspectral data extraction}

Hyperspectral images were captured using a push-broom camera equipped with an 8 mm lens at a 53$^\circ$ field of view. The camera provided 680 wavelength bands and 1280 spatial pixels between 400 and 1700~nm with an approximately 13 nm spectral resolution, and the frame rate was configured to 100~frames~s$^{-1}$. Flicker-free halogen lamps provided illumination across the visible, near-infrared, and shortwave-infrared regions during nighttime and moved synchronously with the camera. At a working distance of 1.0~m, the light source produced a light strip approximately 0.10~m wide and provided a photosynthetically active radiation level at approximately 500~$\mu$mol~m$^{-2}$~s$^{-1}$. During image acquisition, the scanning distance and speed were 1.2~m and 0.06 m s$^{-1}$, respectively, giving a sampling interval of 0.60~mm along the scanning direction and approximately 2000 scan lines per plot.

Raw hyperspectral images were calibrated to relative reflectance using dark and white references, as shown in Equation~\ref{eq:reflectance}. The white reference was acquired once and used throughout the experiment.

\begin{equation}
R(\lambda)
=
\frac{
I_{\mathrm{sample}}(\lambda)-I_{\mathrm{dark}}(\lambda)
}{
I_{\mathrm{white}}(\lambda)-I_{\mathrm{dark}}(\lambda)
}
\label{eq:reflectance}
\end{equation}

Wavelengths below 500~nm and above 1650~nm were excluded because of their low signal-to-noise ratio, leaving 609 spectral bands ranging from 501.10 to 1649.73~nm referred to as VNIR-SWIR. A Savitzky--Golay (SG) filter was then applied to smooth the reflectance spectra \citep{SavitzkyGolay1964}.

Vegetation pixels were separated from the background based on differences in spectral reflectance between the wheat canopy and the background, which were particularly evident around 680~nm. Therefore, 40 consecutive bands in this region were selected to calculate a linearly weighted spectral response for each pixel:

\begin{equation}
t_i
=
\frac{\mathbf{L}\cdot\mathbf{S}_i^{T}}
{\mathbf{L}\cdot\mathbf{L}^{T}}
\times255
\label{eq:rededge_response}
\end{equation}

where $\mathbf{S}_i$ represents the pixel spectrum within the selected bands and $\mathbf{L}$ is a linear weighting vector of length 40. Based on manually labeled vegetation and background pixels, different thresholds were tested to determine an appropriate value of 0.6 for vegetation extraction. Pixels with $t_i>0.6$ were retained as vegetation, and morphological opening and closing were applied to refine the resulting mask before extracting the mean reflectance spectrum of each plot.

To characterize temporal dynamics in wheat canopy, the NDVI was calculated from the mean spectrum of each plot \citep{Bao2013}:

\begin{equation}
\mathrm{NDVI} =
\frac{R_{800}-R_{670}}{R_{800}+R_{670}}
\label{eq:hsi_ndvi}
\end{equation}

where $R_{800}$ and $R_{670}$ denote canopy reflectance at 800~nm and 670~nm, respectively. NDVI was calculated for all available hyperspectral acquisitions throughout the monitoring period. For temporal comparison, NDVI values from plots assigned to the five DI groups were summarized separately for the inoculated (S) and fungicide-protected (D) treatments \citep{Su2019, Arora2014}.

\subsubsection{UAV-based multispectral data extraction}

UAV-based multispectral data (UAV-MS) were collected on the same dates that WheatCruiser was deployed during the field campaign from March 24 to May 20, 2026. A Matrice 350 RTK UAV (DJI, Shenzhen, China) equipped with a RedEdge-MX multispectral camera (MicaSense, USA) was used, and all flights were conducted between 11:00 and 13:00 local time at an altitude of 20 m, with a lateral overlap of 80\% and a forward overlap of 70\%. For radiometric calibration, a reflectance calibration panel was imaged immediately before takeoff and after landing for each flight. Multispectral images were processed and mosaicked using Agisoft Metashape (version 2.2.2, Agisoft LLC, St. Petersburg, Russia) to generate orthomosaics for plot-level analysis. The multispectral camera provided five spectral bands centered at 475, 560, 668, 717, and 842~nm, and NDVI values were calculated with the same equation ~\ref{eq:hsi_ndvi} above, with $R_{800}$ and $R_{670}$ replaced by $R_{842}$ and $R_{668}$, respectively.

Following \citet{Koc2022}, pixels with $NDVI>0.2$ were retained as vegetation, and the mean reflectance of each plot was calculated from all remaining pixels.

\subsubsection{Spectral feature construction}

To account for spectral differences between inoculated (S) and control (D) plots, normalized paired spectral differences (NPSD) were calculated using the reflectance of corresponding plots. Previous studies have demonstrated the value of spectral comparisons between diseased and control wheat plots for distinguishing responses to disease from other sources of variation \citep{Anderegg2019SpectralTemporal, Jing2022DID}. For each wavelength, NPSD was calculated as:

\begin{equation}
\mathrm{NPSD}_{i,t}(\lambda)
=
\frac{
R_{i,t}^{S}(\lambda)-R_{i,t}^{D}(\lambda)
}{
R_{i,t}^{S}(\lambda)+R_{i,t}^{D}(\lambda)
}
\label{eq:npsd}
\end{equation}

where $R_{i,t}^{S}(\lambda)$ and $R_{i,t}^{D}(\lambda)$ denote, respectively, the reflectance of the inoculated and paired control plots for plot pair $i$ at assessment date $t$ and wavelength $\lambda$, so that NPSD characterizes the relative spectral difference between the two treatments on the same assessment date.

For comparison, two additional spectral features were evaluated: the reflectance spectra of the inoculated plots alone (S-only) and baseline-corrected spectral features (PreCorr). PreCorr was calculated by subtracting the mean log reflectance ratio of S to D on March 24 and 27 from the corresponding log reflectance ratio on each assessment date. The NPSD features were used for wavelength selection.

\subsection{Modeling methods}

\subsubsection{Key wavelengths selection}

Not all predictor variables contribute equally to model prediction, and irrelevant or redundant variables can degrade the predictive performance \citep{Peng2005mRMR, Li2009CARS}. Therefore, two wavelength selection methods were evaluated for DI estimation, which are minimum redundancy maximum relevance (mRMR) \citep{Peng2005mRMR} and competitive adaptive reweighted sampling (CARS) \citep{Li2009CARS}. Both methods were applied to the VNIR region (501.10--998.14~nm, 260 wavelengths) and the full hyperspectral range (501.10--1649.73~nm, 609 wavelengths) using the corresponding NPSD data. The mRMR method selected wavelengths by maximizing their relevance to DI while minimizing redundancy among selected wavelengths. Both relevance and redundancy were quantified using mutual information. For mutual information calculation, continuous variables were discretized into three levels using thresholds at $\mu-\sigma$ and $\mu+\sigma$, where $\mu$ and $\sigma$ represent the mean and standard deviation calculated from the training data, respectively. Candidate subsets containing 5, 10, 20, and 30 wavelengths were evaluated. CARS employed 50 Monte Carlo sampling iterations, each using 80\% of the training data, and ranked wavelengths according to partial least squares regression coefficients, with subset sizes constrained between 5 and 30 wavelengths. For both methods, wavelength selection and parameter optimization were performed within the training data using inner cross-validation to avoid information leakage.

To compare the wavelengths selected by mRMR and CARS, the wavelength selections made by the two methods were compared within each outer fold and repetition, yielding 50 comparisons. For each comparison, the numbers of common wavelengths, wavelengths unique to mRMR, and wavelengths unique to CARS were calculated. The Jaccard index was defined as the number of common wavelengths divided by the total number of wavelengths selected by either method, and the coverage of the smaller selection was calculated as the number of common wavelengths divided by the size of the smaller selection.

\subsubsection{Ridge regression}

Spectral variables are often highly correlated, which can increase the risk of model overfitting. Therefore, ridge regression model was selected for DI estimation, as its L2 penalty on the regression coefficients reduces the risk of overfitting\citep{HoerlKennard1970}. The model coefficients were estimated by

\begin{equation}
(\hat{\beta}_0,\hat{\boldsymbol{\beta}})
=
\arg\min_{\beta_0,\boldsymbol{\beta}}
\left[
\sum_{i=1}^{n}
\left(
y_i-\beta_0-\mathbf{x}_i^{T}\boldsymbol{\beta}
\right)^2
+
\alpha \lVert\boldsymbol{\beta}\rVert_2^2
\right]
\end{equation}

where $y_i$ is the observed DI, $\mathbf{x}_i$ is the input feature vector, $\beta_0$ is the intercept, $\boldsymbol{\beta}$ is the vector of regression coefficients, and $\alpha$ is the regularization parameter.

Within each cross-validation fold, the spectral features were standardized using the mean and standard deviation computed from the training data only. These training-derived values were then used to standardize the validation data, thereby preventing data leakage. The regularization parameter $\alpha$ was selected from 30 logarithmically spaced values between $10^{-4}$ and $10^{4}$ using five-fold inner group-aware cross-validation, based on the lowest mean validation root mean square error (RMSE). Model performance was evaluated using repeated 10-fold group-aware cross-validation, with five repetitions, to reduce potential bias in performance evaluation \citep{Varma2006, Roberts2017}. Two grouping schemes were evaluated: plot-pair CV and genotype-blocked CV. In plot-pair CV, all data from the same plot pair were assigned to the same fold, regardless of assessment date. In genotype-blocked CV, all plot pairs and observations from the same genotype were assigned to the same fold. The same grouping scheme was used for both inner and outer cross-validation.

Model performance was assessed using $R^2$, RMSE, and mean absolute error (MAE), calculated from pooled out-of-fold predictions for each repetition and reported as the mean $\pm$ standard deviation across five repetitions. Additionally, 95\% confidence intervals were estimated using 10,000 bootstrap resamples of the out-of-fold predictions. Genotypes ($n=146$) were sampled with replacement, retaining all corresponding plot pairs and observations across dates. For each resample, performance metrics were calculated separately for the five cross-validation repetitions and then averaged. Bootstrap resampling at the plot-pair level ($n=151$) was also performed. Paired bootstrap resampling was used to evaluate differences in predictive performance between NPSD and S-only models.

\subsubsection{Model development for DI estimation}

A total of 151 matched S and D plot pairs, representing 146 unique genotypes, were used for DI estimation across four assessment dates, yielding 604 plot-date observations. The response variable was the manually assessed DI value for each S plot. Seven spectral inputs were compared using NPSD. One was UAV-MS, acquired from a separate platform. The other six were wavelength ranges derived from the WheatCruiser hyperspectral data, comprising the VNIR wavelengths, the VNIR-SWIR range retained after quality filtering, and four subsets obtained by applying the two wavelength selection methods (mRMR and CARS), resulting in four further datasets (VNIR-mRMR, VNIR-SWIR-mRMR, VNIR-CARS, and VNIR-SWIR-CARS). Models using S-only and baseline-corrected spectral features were also evaluated. All models were evaluated using the repeated nested group-aware cross-validation framework described in Section~2.5.2. Partial least squares regression (PLSR) was also evaluated using the same genotype-blocked CV splits. The number of latent variables was selected independently within each outer training set using five-fold grouped CV. Candidate numbers were 1, 2, 3, 5, 8, 12, 16, 20, and 30, subject to the available number of predictors. The number yielding the lowest mean RMSE across the inner validation folds was selected, with preference given to fewer latent variables in the case of ties. The model was then refitted on the entire outer training set and used to predict the held-out fold.

% =========================================================
% 3. Results
% =========================================================
\section{Results}

\subsection{Manual assessment}

\begin{figure}[H]
    \centering
    \WCincludegraphics[width=\linewidth]{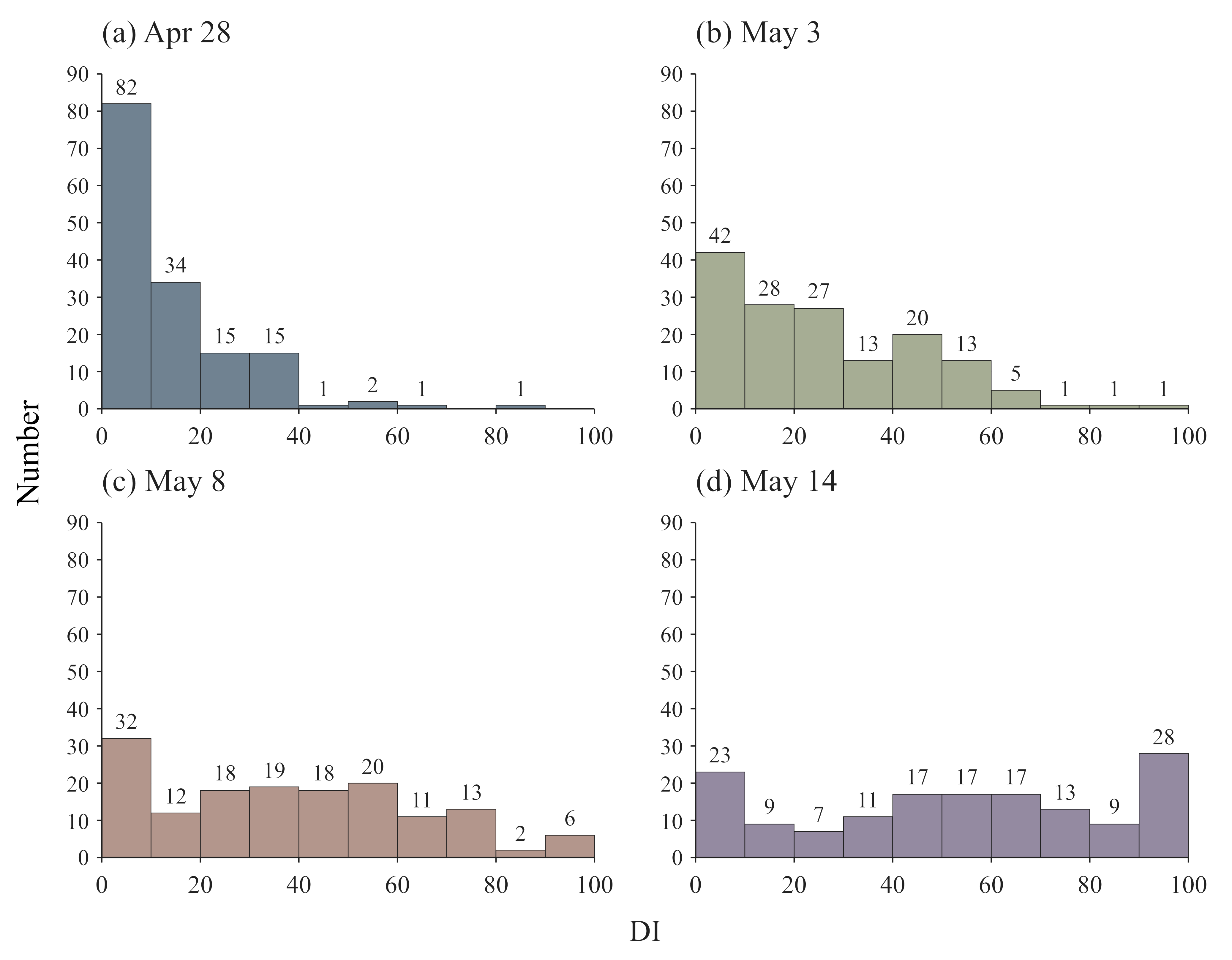}
    \caption{DI distribution in 151 inoculated plots at four assessment dates in 2026: (a) April 28, (b) May 3, (c) May 8, and (d) May 14.}
    \label{fig:di_distribution}
\end{figure}

Manual assessments showed a progressive change in DI distribution toward higher values as stripe rust developed (Figure~\ref{fig:di_distribution}). On April 28, most inoculated plots exhibited low disease severity, with 82 of the 151 plots falling within the DI range between 0 and 10. The number of plots in this range decreased to 23 on May 14. Meanwhile, the distribution shifted toward higher DI values, with 28 plots reaching the 90--100 range by May 14, indicating substantial variation in disease progression among plots.

\subsection{Field operation performance of WheatCruiser}

WheatCruiser was deployed across 312 plots over 14 field campaigns and successfully completed 4318 of the 4368 planned plot-level image acquisitions, representing an acquisition success rate of 98.9\%. All 50 incomplete acquisitions occurred during the campaign on April 30, when data acquisition was interrupted by adverse weather.

\begin{figure}[H]
    \centering
    \WCincludegraphics[width=\textwidth]{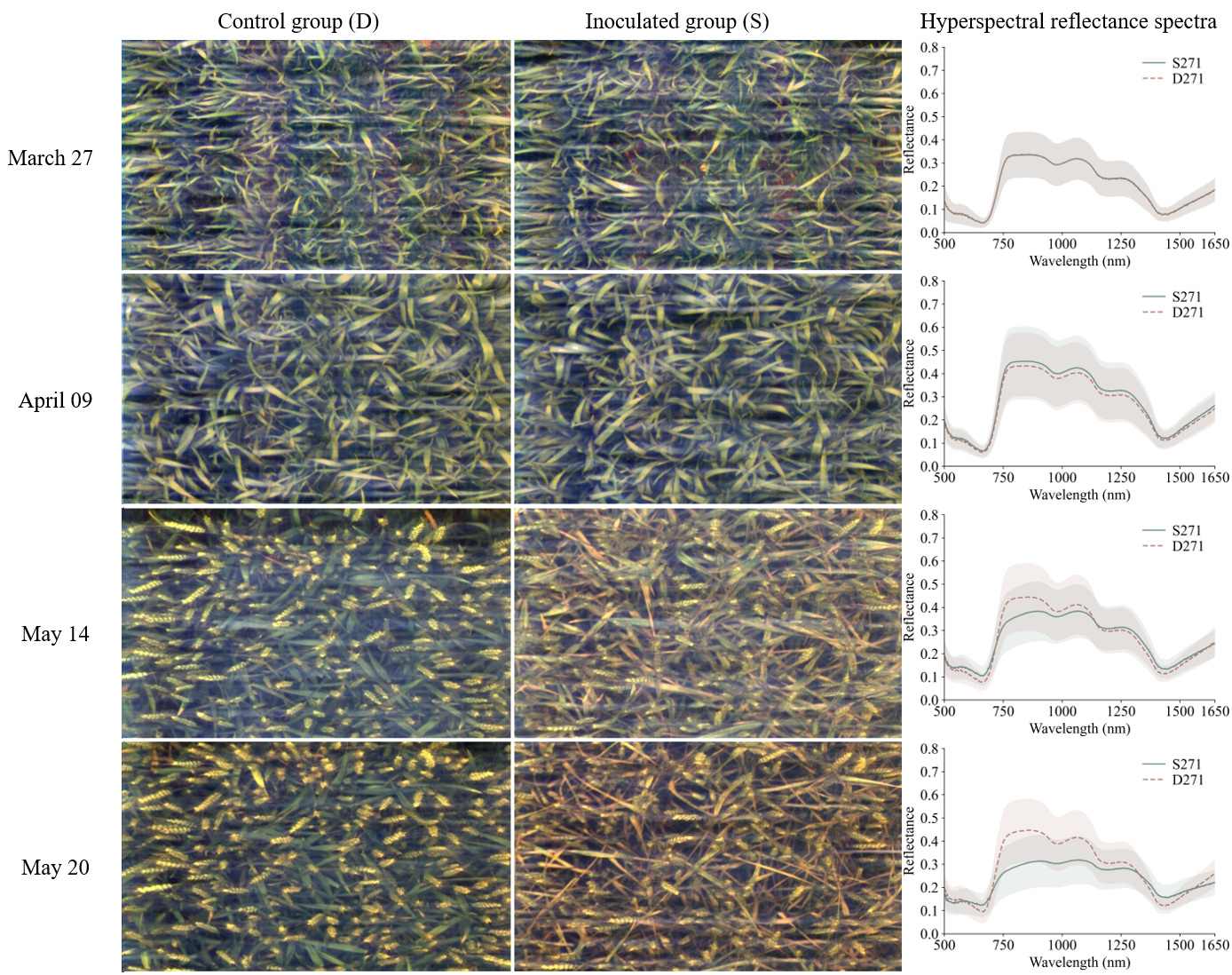}
    \caption{Multi-temporal hyperspectral data acquired by WheatCruiser from selected wheat plots. Canopy images and corresponding reflectance spectra are shown for the S and D plots of the same genotype across assessment dates. Shaded regions indicate within-plot spectral variability.}
    \label{fig:multitemporal_hsi}
\end{figure}

Figure~\ref{fig:multitemporal_hsi} presents hyperspectral images of wheat canopy and the corresponding mean spectra of S and D plots of the same genotype across assessment dates before and after inoculation, during which both canopy appearance and spectral reflectance change over time in the two treatments.

\subsection{NDVI-based characterization of stripe rust dynamics across genotypes}

\begin{figure}[H]
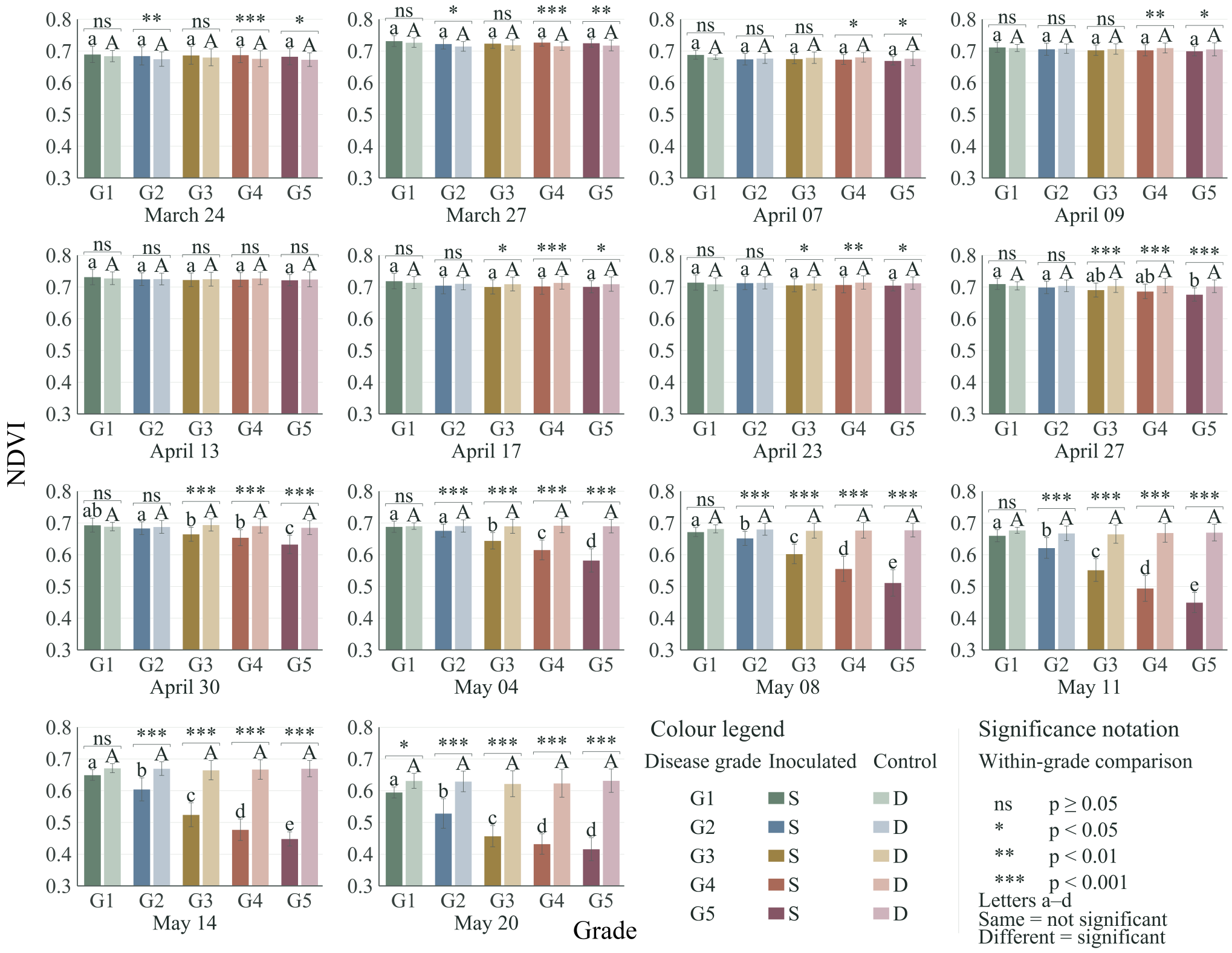

    \centering
    \WCincludegraphics[width=\textwidth]{fig6}
    \caption{Temporal dynamics of NDVI across five DI groups. Each panel represents one assessment date and shows the mean NDVI of S and D plots within each DI group (G1--G5). Error bars indicate standard deviations. Differences between corresponding S and D plots were evaluated using paired $t$-tests (ns, $p\geq0.05$; *, $p<0.05$; **, $p<0.01$; ***, $p<0.001$). Lowercase and uppercase letters indicate comparisons among DI groups within the S and D treatments, respectively, based on Welch's $t$-tests with Holm adjustment. Groups sharing at least one letter are not significantly different.}
    \label{fig:temporal_ndvi}
\end{figure}

NDVI calculated from hyperspectral data was used to characterize the temporal dynamics of canopy status across the five DI groups (Figure~\ref{fig:temporal_ndvi}). Before inoculation, differences in mean NDVI among DI groups were small, although significant differences between S and D plots of the same genotype were already observed in G2, G4, and G5. As stripe rust progressed, NDVI of S plots declined over time, with stronger reductions in the groups with higher DI values, whereas D plots remained comparatively stable. From late April onward, differences among DI groups, as well as between corresponding S and D plots, became more evident. By May 8, NDVI in S plots was significantly lower than in D plots for G2--G5 ($p<0.001$).

\subsection{Model performance for DI estimation}

\begin{figure}[htbp]
    \centering
    \WCincludegraphics[width=\linewidth]{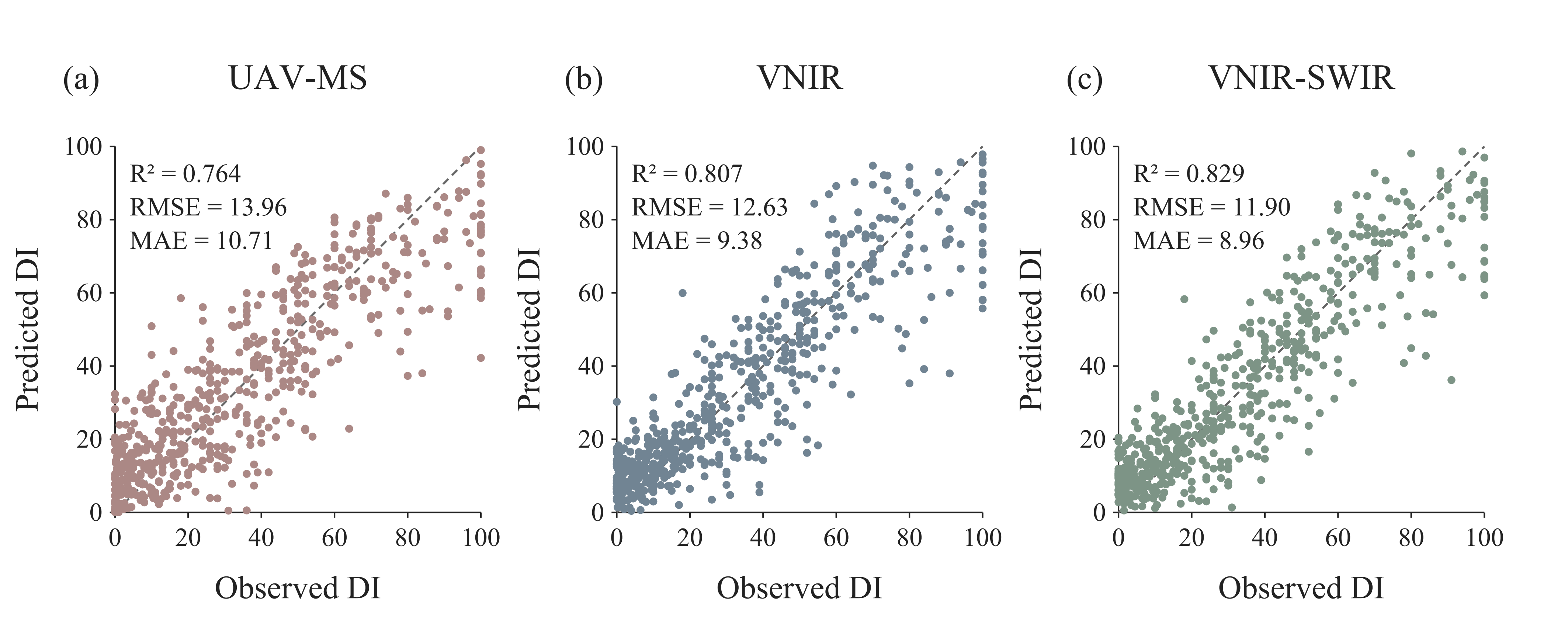}
    \caption{Manually assessed DI versus model predictions using (a) UAV-MS, (b) VNIR, and (c) VNIR-SWIR under genotype-blocked CV. Each panel shows the pooled out-of-fold predictions ($n=604$) from the first repetition of the outer 10-fold CV. Dashed lines indicate the 1:1 relationship.}
    \label{fig:di_prediction}
\end{figure}

Across the four disease assessment dates, models trained on hyperspectral data achieved higher DI estimation accuracy than the model trained on UAV-MS (Table~\ref{tab:di_model_performance}). Under genotype-blocked CV, the model using the VNIR-SWIR achieved the highest predictive performance ($R^2 = 0.832 \pm 0.003$), followed by VNIR ($R^2 = 0.812 \pm 0.003$) and UAV-MS ($R^2 = 0.766 \pm 0.001$). The same ranking was observed for RMSE and MAE. Figure~\ref{fig:di_prediction} shows the pooled out-of-fold predictions from the first repetition of genotype-blocked CV, using identical outer fold assignments for the three spectral configurations.

Wavelength selection substantially reduced the number of spectral variables while retaining much of the predictive performance (Table~\ref{tab:di_model_performance}). For the VNIR spectrum, the model using wavelengths selected by mRMR achieved an $R^2$ of $0.812 \pm 0.005$ with a median of 30 selected wavelengths, comparable to the model using VNIR wavelengths. For the VNIR-SWIR range, the model using wavelengths selected by mRMR achieved a lower $R^2$ of $0.804 \pm 0.004$, compared with 0.832 for the model using VNIR-SWIR wavelengths. Models using wavelengths selected by CARS performed worse than those using mRMR in both spectral ranges. The model using VNIR-SWIR wavelengths achieved the highest DI estimation accuracy among all configurations.

Under plot-pair CV, only a few wavelengths were selected by both mRMR and CARS. Across 50 paired comparisons, the two methods shared an average of 3.64 wavelengths in the VNIR range and 1.64 in the VNIR-SWIR range. The corresponding mean Jaccard indices were 7.27\% and 3.17\%. The wavelengths most frequently selected by mRMR were mainly concentrated between 666 and 723~nm. In contrast, CARS favored wavelengths between 526 and 608~nm and 756 and 764~nm. Among the frequently selected wavelengths, the two methods shared only 669.59~nm in the VNIR range and none in the VNIR-SWIR range.

\begin{table}[H]
\centering
\caption{DI estimation performance across seven spectral configurations using NPSD and ridge regression under genotype-blocked CV.}
\label{tab:di_model_performance}
\footnotesize
\setlength{\tabcolsep}{3pt}
\begin{tabular*}{\linewidth}{@{\extracolsep{\fill}}lcccc@{}}
\toprule
Configuration & Bands & $R^2$ & RMSE & MAE \\
\midrule
UAV-MS & 5 & $0.766\pm0.001$ & $13.93\pm0.04$ & $10.70\pm0.03$ \\
VNIR & 260 & $0.812\pm0.003$ & $12.48\pm0.11$ & $9.30\pm0.07$ \\
VNIR-SWIR & 609 & $\mathbf{0.832\pm0.003}$ & $\mathbf{11.80\pm0.09}$ & $\mathbf{8.90\pm0.06}$ \\
\midrule
VNIR-mRMR & 30 & $0.812\pm0.005$ & $12.48\pm0.17$ & $9.30\pm0.16$ \\
VNIR-SWIR-mRMR & 30 & $0.804\pm0.004$ & $12.73\pm0.13$ & $9.53\pm0.08$ \\
VNIR-CARS & 29 & $0.793\pm0.003$ & $13.08\pm0.10$ & $9.77\pm0.04$ \\
VNIR-SWIR-CARS & 29 & $0.784\pm0.006$ & $13.37\pm0.17$ & $9.88\pm0.13$ \\
\bottomrule
\end{tabular*}

\vspace{2pt}
\begin{minipage}{\linewidth}
\footnotesize
\textit{Note:} Values are mean $\pm$ standard deviation across five repetitions of nested genotype-blocked cross-validation. Band counts for mRMR and CARS are medians across outer cross-validation fits.
\end{minipage}
\end{table}

For models using NPSD, predictive performance was similar under plot-pair CV and genotype-blocked CV, with differences in $R^2$ of less than 0.002 across all seven spectral configurations.

Models using NPSD achieved slightly higher predictive performance than those using S-only spectra across the three full spectral configurations (Table~\ref{tab:spectral_feature_comparison}). Baseline-corrected features did not further improve DI estimation relative to NPSD in these configurations.

\begin{table}[H]
\centering
\caption{DI estimation performance using different spectral features under genotype-blocked CV.}
\label{tab:spectral_feature_comparison}
\footnotesize
\setlength{\tabcolsep}{3pt}
\begin{tabular*}{\linewidth}{@{\extracolsep{\fill}}llccc@{}}
\toprule
Configuration & Input & $R^2$ & RMSE & MAE \\
\midrule
UAV-MS & S-only & 0.761 & 14.08 & 10.87 \\
       & NPSD & \textbf{0.766} & \textbf{13.93} & \textbf{10.70} \\
       & PreCorr & 0.762 & 14.04 & 10.90 \\
\midrule
VNIR & S-only & 0.812 & 12.49 & 9.43 \\
     & NPSD & 0.812 & \textbf{12.48} & \textbf{9.30} \\
     & PreCorr & 0.804 & 12.73 & 9.59 \\
\midrule
VNIR-SWIR & S-only & 0.825 & 12.03 & 8.97 \\
          & NPSD & \textbf{0.832} & \textbf{11.80} & \textbf{8.90} \\
          & PreCorr & 0.825 & 12.04 & 9.09 \\
\bottomrule
\end{tabular*}

\vspace{2pt}
\begin{minipage}{\linewidth}
\footnotesize
\textit{Note:} Values are means across five repetitions of nested genotype-blocked cross-validation.
\end{minipage}
\end{table}

For the VNIR-SWIR model using NPSD, the 95\% confidence intervals obtained by bootstrap resampling of genotypes were 0.801--0.858 for $R^2$, 10.71--12.87 for RMSE, and 8.13--9.71 for MAE. Similar confidence intervals were obtained by resampling plot pairs.

For the VNIR-SWIR model using NPSD, PLSR achieved an $R^2$ of 0.826, an RMSE of 11.99, and an MAE of 9.13, showing predictive performance comparable to ridge regression.

% ========================================================
\section{Discussion}

\subsection{DI estimation by Proximal hyperspectral imaging}

The models trained on hyperspectral data captured by WheatCruiser showed higher accuracy for DI estimation than those trained on UAV-MS data. These results reflect the performance of the two sensing systems under their respective acquisition conditions, which differ in spectral coverage, spatial resolution, imaging geometry, and illumination. The model using all VNIR-SWIR wavelength bands performed slightly better than the model using only VNIR wavelengths. The modest improvement from using the full spectral range suggests that comparable accuracy for DI estimation may be achievable with fewer wavelengths.

Within the VNIR range, mRMR selected a median of 30 wavelengths. The resulting models performed similarly to the model using all VNIR wavelengths, suggesting that much of the spectral information in this range was redundant for DI estimation. However, neither mRMR nor CARS matched the performance of the VNIR-SWIR wavelength model when applied to the complete spectral range. Both methods were limited to 30 selected wavelengths, which may have restricted their ability to retain the predictive performance of the full spectrum.

The two methods also favored different spectral regions. mRMR frequently selected wavelengths in the red and red-edge regions, whereas CARS favored wavelengths in the green and near-infrared regions. The limited overlap between the two wavelength selections indicates that the wavelengths identified were algorithm dependent. However, neighboring wavelengths often carry similar spectral information, so the two methods may not be as inconsistent as the overlap suggests.
Additional wavelength selection methods could be compared to identify wavelengths and spectral regions consistently selected across methods. These candidate wavelengths could then be tested across growing seasons and field environments to evaluate their potential of multispectral sensors at lower price.

\subsection{WheatCruiser design and field operation}

The main contribution of WheatCruiser lies in combining field mobility with controlled data acquisition, enabling repeated plot-level monitoring of stripe rust development. Decoupling image acquisition from chassis travel in this way reduces the influence of chassis speed variation as a source of inconsistency in scan geometry and provides a well-defined motion for the hyperspectral sensor. RTK-guided navigation positions the platform at designated plots. The high-clearance chassis and adjustable wheel track accommodate different plot layouts, while the vertically adjustable sensor module accommodates changes in canopy height over the growing season. 

UAVs can rapidly survey large experimental areas, whereas WheatCruiser collects hyperspectral images close to the wheat canopy using an independent scanning mechanism. Stripe rust often develops unevenly within a plot, with infected leaves occurring alongside relatively healthy foliage. Averaging reflectance across an entire plot, as done in this study, may obscure these local differences. The original hyperspectral images retain spatial information that could be used to examine disease variation within individual plots as stripe rust develops.

Nighttime acquisition with onboard illumination offers a further practical advantage. With ambient light negligible at night, WheatCruiser operates under illumination from a flicker-free halogen light source, reducing the influence of inconsistent solar radiation over multi-temporal imaging acquisition \citep{xu2025nighttime}. In comparison, passive UAV imaging depends on natural sunlight and requires careful radiometric correction to account for changes in illumination over time \citep{Swaminathan2024UAVCalibration}. However, the present field results demonstrate operational feasibility, and radiometric and geometric repeatability remain to be quantified through dedicated experiments. The halogen light source also provides illumination in the shortwave-infrared region, supporting the extended spectral coverage of the hyperspectral camera.

The rated chassis payload of 200~kg and linear-stage payload of 20~kg allow multiple sensors to operate simultaneously, providing extensibility for phenotyping applications beyond stripe rust resistance.

Fixed gantry systems can also accommodate multiple sensors and provide controlled illumination, but they require permanent infrastructure at the experimental site \citep{Virlet2017, xu2025traitdiscover}. WheatCruiser combines the mobility of ground vehicles with independent hyperspectral scanning and nighttime illumination (Table~\ref{tab:platform_comparison}).

\begin{table}[!p]
\centering
\caption{Comparison of representative ground-based field phenotyping platforms.}
\label{tab:platform_comparison}

\footnotesize
\setlength{\tabcolsep}{3pt}
\renewcommand{\arraystretch}{1.08}

\begin{tabularx}{\linewidth}{
    @{}
    >{\hsize=1.02\hsize\linewidth=\hsize\raggedright\arraybackslash}X
    >{\hsize=1.15\hsize\linewidth=\hsize\raggedright\arraybackslash}X
    >{\hsize=0.85\hsize\linewidth=\hsize\raggedright\arraybackslash}X
    >{\hsize=1.13\hsize\linewidth=\hsize\raggedright\arraybackslash}X
    >{\hsize=0.85\hsize\linewidth=\hsize\raggedright\arraybackslash}X
    @{}
}

\toprule
Platform &
Mobility and control &
Clearance and payload &
Sensors &
Illumination \\
\midrule

BreedVision \citep{Busemeyer2013}
& Tractor-towed
& --
& HSI, RGB, 3D cameras, laser sensors, light curtains
& Shading; halogen lamps \\

\addlinespace[2pt]

Field Scanalyzer \citep{Virlet2017}
& Fixed rails; automated three-axis motion
& 500~kg (sensor bay)
& HSI, RGB, thermal, 3D laser, fluorescence
& Sunlight for HSI; active lighting for some sensors \\

\addlinespace[2pt]

Phytobike \citep{Bohnenkamp2019}
& Manual movement; linear scanning
& --
& VNIR HSI (400--1000~nm)
& Diffused sunlight \\

\addlinespace[2pt]

Electric platform \citep{PerezRuiz2020}
& Self-propelled; manual driving; odometry
& --
& LiDAR, reflectance sensors
& -- \\

\addlinespace[2pt]

Phenocart \citep{Koc2022}
& Manual movement
& --
& RGB, NIR camera, spectrometers (340--820~nm)
& Sunlight \\

\addlinespace[2pt]

TraitDiscover \citep{xu2025nighttime,xu2025traitdiscover}
& Fixed gantry; automated three-axis motion
& --
& RGB, HSI, LiDAR, thermal, photosynthesis imaging
& Active nighttime lighting \\

\addlinespace[2pt]

High-clearance robot \citep{Hu2025}
& Self-propelled; GNSS/INS localization; trajectory tracking
& 1.60~m (chassis height)
& --
& -- \\

\addlinespace[2pt]

Phenotyping robot \citep{Su2025}
& Four-wheel drive and steering; remote control; GPS-triggered sensing
& 1.50~m; 10~kg (gimbal)
& Multispectral, thermal, RGB-D
& -- \\

\midrule

\textbf{WheatCruiser} (this study)
& RTK waypoint navigation; independent linear scanning
& 1.50~m; 200~kg (chassis), 20~kg (stage)
& VNIR-SWIR HSI (400--1700~nm)
& Nighttime halogen lamps (2.0~kW) \\

\bottomrule
\end{tabularx}

\par\vspace{3pt}
\begin{minipage}{\linewidth}
\footnotesize
\textit{Note:} HSI, hyperspectral imaging; GNSS/INS,
global navigation satellite system/inertial navigation
system. Dashes indicate information not verified from
the cited references. Payloads refer to the specified
components.
\end{minipage}
\end{table}

\subsection{Temporal disease monitoring and paired spectral analysis}

The NDVI dynamics illustrate the value of multi-temporal monitoring for characterizing stripe rust development. Differences among DI groups were relatively small early in the monitoring period, but NDVI in inoculated plots declined as stripe rust developed, particularly in groups with higher DI. In contrast, NDVI in fungicide-protected plots remained relatively stable, and differences between treatments became more pronounced from late April. This pattern is consistent with previous studies using canopy spectral measurements to assess wheat rust under field conditions \citep{Koc2022, Blasch2023WheatRust}. Because the groups were defined using DI assessed on May 8, these dynamics describe canopy changes associated with subsequent disease severity rather than demonstrating early DI prediction.

The paired experimental design provided an opportunity to compare spectral responses between inoculated and fungicide-protected plots of the same genotype. However, NDVI is not specific to stripe rust, as crop development, canopy structure, senescence, and local field conditions may also influence canopy reflectance \citep{Mahlein2013, Tian2026RicePathogen}. Differences between the two treatments were already evident before inoculation, suggesting that the subsequent spectral differences could not be explained by disease development alone. In this study, NPSD were calculated from corresponding S and D plots on each assessment date to characterize their relative spectral responses. This approach incorporates information from control plots of the same genotype \citep{Jing2022DID}, but does not fully remove the pre-existing differences or other sources of variation, including potential effects of fungicide application. NPSD provided only a small improvement in DI estimation over S-only spectra, and baseline correction did not further improve predictive performance. The comparable performance of S-only models also suggests the potential of WheatCruiser for use in breeding trials without paired control plots.

\subsection{Limitations and future work}

This study was conducted at a single field site within a single growing season and lacked an independent dataset for external validation. Although genotype-blocked CV evaluated DI estimation for genotypes not included in model training, model transferability across years, locations, and assessment dates remains untested. The repeatability of manual disease assessments was not quantified. Further comparison of platform performance would require sensors with comparable spectral responses and controlled acquisition conditions.

Future work could also analyze the hyperspectral images acquired by WheatCruiser at finer spatial scales to examine variation in stripe rust severity within individual plots. Segmenting wheat leaves and spikes would allow their spectral responses to infection to be analyzed separately, although validating such analyses would require disease assessments at the leaf and spike scales.

Future work could extend WheatCruiser with additional modalities such as RGB, chlorophyll fluorescence, and thermal infrared cameras. Chlorophyll fluorescence has been used to detect physiological changes in wheat leaves infected by stripe rust \citep{Atta2023Fluorescence}, while thermal and RGB imaging have also been applied to assess wheat stripe rust severity \citep{Singh2022ThermalVisible, Liu2024StripeRustPocket}. Combining these sensors with hyperspectral imaging could provide information on photosynthetic activity, canopy temperature, and visible disease symptoms. Existing studies \citep{Deng2026Hyperspectral3D} have shown that jointly using hyperspectral imagery and 3D plant models enables the spatial mapping of physiological traits. Applying this approach to WheatCruiser could combine canopy structural information with spectral responses to characterize disease-related changes in three dimensions.

Future work should extend WheatCruiser to larger breeding populations and diverse field environments. Integrating multi-temporal phenotypic data with environmental and genomic information could help characterize genotype-specific disease responses and their environmental dependence, thereby supporting cross-environment resistance evaluation and germplasm selection in breeding programs \citep{Bucksch2026Phenomics, Li2026PhenomicsEnviromics}.

\section{Conclusions}

This study presents WheatCruiser, a mobile proximal phenotyping platform, and evaluates its performance for multi-temporal monitoring of wheat stripe rust in breeding trials. Over 14 monitoring dates, WheatCruiser automatically completed 4318 hyperspectral data acquisitions across 312 plots, accounting for 98.9\% of the scheduled acquisitions. Among the seven spectral configurations, the full VNIR-SWIR dataset provided the highest DI estimation accuracy under genotype-blocked CV. Within the VNIR range, mRMR selected a median of 30 wavelengths while retaining predictive performance comparable to that of the full VNIR spectrum. Models using spectra from inoculated plots alone performed similarly to those using NPSD. By combining field mobility, independent scanning, and onboard illumination, WheatCruiser is readily extensible to further phenotyping tasks.

% =========================================================
% Acknowledgments
% =========================================================
% Add an Acknowledgments section here if needed after author confirmation.

% =========================================================
% Author Contributions

\section*{Author Contributions}

Qingping Ling: Writing -- original draft, Methodology, Software, Investigation, Formal analysis, Data curation, Visualization.
Jinxin Yang: Investigation, Visualization.
Wenzhe Deng: Investigation.
Jianhui Wu: Resources, Supervision.
Bo Li: Writing -- review \& editing, Supervision.
Libo Zhang: Writing -- review \& editing, Supervision.
Yunkai Yue: Investigation.
Rui Yu: Resources.
Dejun Han: Resources, Supervision.
Qingdong Zeng: Writing -- review \& editing, Supervision.
Tingting Wu: Conceptualization, Supervision, Project administration, Funding acquisition, Writing -- review \& editing.

% =========================================================
% Add the final CRediT author-contribution statement after all authors confirm their roles.

\section*{Funding}

This work was supported by the National Natural Science Foundation of China (Grant No.~32670551).

\section*{Conflicts of Interest}

The authors declare no conflict of interest.

\section*{Declaration of generative AI in scientific writing}

During the preparation of this work, the authors used ChatGPT (OpenAI) to improve the language and readability of the manuscript, correct grammatical errors, and assist with translation. After using this tool, the authors reviewed and edited the content as needed and take full responsibility for the content of the published article.

\bibliographystyle{elsarticle-harv}
\bibliography{references}

\end{document}